\documentclass[11pt]{article}

\usepackage{acl}
\usepackage{times}
\usepackage{latexsym}
\usepackage[T1]{fontenc}
\usepackage[utf8]{inputenc}
\usepackage{microtype}
\usepackage{inconsolata}
\usepackage{graphicx}
\usepackage{placeins}
\usepackage{booktabs}
\usepackage{amsmath}
\usepackage{colortbl}
\usepackage{multirow}
\usepackage[most]{tcolorbox}
\newcommand{\promptfont}{\ttfamily\fontsize{8.5}{10}\selectfont}
\definecolor{promptinput}{RGB}{78,112,158}
\definecolor{prompttarget}{RGB}{74,134,98}
\definecolor{promptcase}{RGB}{122,88,150}
\tcbset{
  inputbox/.style={colframe=promptinput, colbacktitle=promptinput, colback=promptinput!6},
  targetbox/.style={colframe=prompttarget, colbacktitle=prompttarget, colback=prompttarget!6}}
\newtcblisting{promptbox}[1][]{
  enhanced, listing only, breakable=false,
  colback=gray!6, colframe=gray!55, colbacktitle=gray!55, coltitle=white,
  fonttitle=\small\bfseries, boxrule=1.2pt, arc=5pt,
  left=6pt, right=6pt, top=3pt, bottom=1pt, toptitle=1pt, bottomtitle=1pt,
  listing options={basicstyle=\promptfont, breaklines=true,
    breakatwhitespace=true, breakindent=0pt, columns=fullflexible,
    keepspaces=true, showstringspaces=false, upquote=true,
    literate={-}{{-}}1, moredelim={[is][\normalfont\itshape]{(*}{*)}}},
  #1}

\usepackage{amsmath,amsfonts,bm}

\def\eqref#1{equation~\ref{#1}}

\def\1{\bm{1}}

\DeclareMathAlphabet{\mathsfit}{\encodingdefault}{\sfdefault}{m}{sl}
\SetMathAlphabet{\mathsfit}{bold}{\encodingdefault}{\sfdefault}{bx}{n}

\newcommand{\qwenicon}{%
  \raisebox{-0.3\height}{\includegraphics[height=3.2ex]{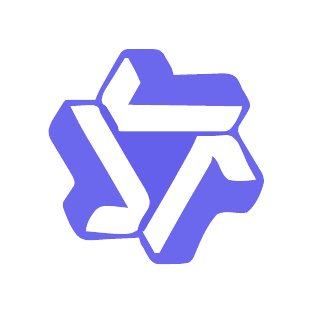}}%
}
\DeclareRobustCommand{\prompticon}{%
  \raisebox{-0.18em}{\includegraphics[height=1.05em]{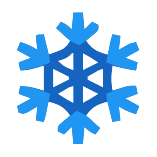}}%
}
\DeclareRobustCommand{\trainicon}{%
  \raisebox{-0.18em}{\includegraphics[height=1.05em]{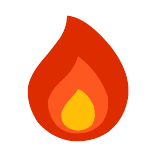}}%
}

\makeatletter
\renewcommand\paragraph{\@startsection{paragraph}{4}{\z@}{0.8ex \@plus 0.3ex \@minus 0.2ex}{-1em}{\normalsize\bfseries}}
\makeatother

\title{CoWISE: Jointly Training LLM Agents and World Models to \\ Express and Use World Information}

\author{
\textbf{Qing Zong\textsuperscript{1}},
\textbf{Yue Guo\textsuperscript{2}},
\textbf{Zecong Tang\textsuperscript{3}},
\textbf{Yisen Gao\textsuperscript{1}},
\textbf{Jiayu Liu\textsuperscript{1}},
\textbf{Yuxuan Liu\textsuperscript{1}},\\
\textbf{Zhanqiu Zhang\textsuperscript{2}},
\textbf{Yiwen Guo\textsuperscript{4,\textdagger}},
\textbf{Yangqiu Song\textsuperscript{1,\textdagger}}\\ 
\textsuperscript{1}Hong Kong University of Science and Technology \quad
\textsuperscript{2}LIGHTSPEED \\
\textsuperscript{3}The University of Hong Kong \quad
\textsuperscript{4}Independent Researcher \\
\texttt{qzong@cse.ust.hk, ireneyueguo@tencent.com}
}

\begin{document}
\maketitle
\begingroup
\renewcommand{\thefootnote}{\textdagger}
\footnotetext{Corresponding authors.}
\endgroup

\begin{abstract}
World models help large language model agents anticipate action outcomes, but are mostly trained to reproduce the real next observation.
When guiding agent decisions, however, such exact predictions waste world-model capacity on irrelevant details that can also bury what the agent needs.
We propose CoWISE, which learns the content and form of world-model predictions from the agent's task outcome.
A cold start teaches the world model diverse text and code forms.
During joint training, the agent keeps or revises each action based on world-model predictions, so the task outcome selects those that help the agent succeed.
Unlike prior joint training, where the world model still reproduces the environment and gains only more training data from the improving agent, CoWISE lets it adapt what it expresses as the agent's abilities change.
Since both roles share one backbone, the agent in turn internalizes the world model's abilities: beyond anticipating action outcomes, it also learns to locate important world information in real observations.
With only 7B and 9B backbones, CoWISE outperforms all baselines and many frontier API-called models on four benchmarks.
Analyses confirm both effects: the agent performs well alone and under noisy observations, and the world model's preferred forms vary across tasks but remain consistent across backbones, showing that task outcome indeed shapes them.
\footnote{\url{https://github.com/HKUST-KnowComp/CoWISE}} 
\end{abstract}

\section{Introduction}
\label{sec:introduction}

\begin{figure}[t]
\centering
\includegraphics[width=\columnwidth]{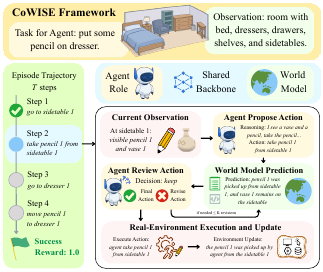}
\vspace{-0.3in}
\caption{An example step of a CoWISE rollout.}
\vspace{-0.2in}
\label{fig:case_study}
\end{figure}

Large language model (LLM) agents increasingly rely on world models to anticipate action outcomes, for action planning~\citep{chae2025webagents,liu2026comap}, agent training~\citep{fang2025webevolver,lu2026paw,zuo2026qwen}, and harness optimization~\citep{chen2026bco,gao2026harness}.
Despite these uses, most world models are trained to predict the real next observation, so a better world model largely means a more faithful one.

However, when world-model predictions are used to guide agent decisions, matching the environment is costly for the world model and not necessarily helpful for the agent.
The world model spends capacity on details that are hard to predict or irrelevant to the task~\citep{lecun2022path}, which can also bury the few pieces of information the agent needs~\citep{lambert2020objective,grimm2020value}.
Prior work has explored other ways to express world information.
WMA~\citep{chae2025webagents} finds that predicting state changes works better in web navigation, and VAGEN~\citep{wang2025vagen} shows that different tasks favor different representations.
Yet these representations remain predefined.
We argue that the content and form of world-model predictions should instead be learned from the agent's task outcome.

We therefore introduce \textbf{CoWISE}, which jointly trains the LLM agent and world model to express and use the \textbf{W}orld \textbf{I}nformation that matters for the task, and develops a \textbf{S}hared s\textbf{E}nse of it by training both roles in one backbone, so that they \textbf{Co}operate and become ``\textbf{WISE}'' together.
Learning from the task outcome raises three questions.

First, how can the task outcome tell which world-model predictions are useful?
In CoWISE, the agent proposes an action, the world model predicts its outcome, and the agent keeps or revises the action (Figure~\ref{fig:case_study}).
Since this prediction affects the executed action, the task outcome rewards predictions that help the agent succeed and penalizes those that mislead it.
Existing methods also jointly train the world model with the evolving agent, using separate models~\citep{fang2025webevolver,liu2026comap} or a shared backbone~\citep{lu2026paw}, but fix its objective to reproducing the real environment or a predefined form of it~\citep{wang2025vagen}.
The world model thus improves mainly from additional training data rather than from pressure imposed by the improving agent.
In CoWISE, it instead adapts what it expresses as the agent's abilities change.

Second, in what forms can the world model express world information?
The task outcome can only reinforce forms the world model already produces, and a world model trained only to predict the real next observation offers a single form.
CoWISE therefore constructs cold-start data that describe real transitions in diverse forms, including full next states, state changes, structured facts, task-relevant summaries, and executable code that computes the next state.
The world model thus learns diverse expressions, and joint reinforcement learning lets the task outcome determine which forms it favors.

Finally, how can the agent benefit from what the world model learns?
Both roles must identify which world information matters, the world model to decide what to predict, and the agent to locate what it needs in each real observation.
Since CoWISE trains both roles in one backbone, the agent not only internalizes the ability to anticipate action outcomes~\citep{lu2026paw}, but also reuses the world model's sense of which world information matters, helping it focus on what is important in real observations and stay robust to noise.

Our contributions are as follows: (1) We propose CoWISE, which learns diverse forms of world information in a cold start and lets the agent's task outcome select among them during joint training. With only 7B and 9B backbones, it outperforms all baselines and many frontier API-called models on four benchmarks. (2) The agent performs well alone and stays robust to noisy observations, showing that it internalizes the abilities of the world model: beyond anticipating action outcomes, it also learns to identify which world information matters. (3) The forms favored by the world model vary across tasks but remain consistent across backbones, supporting our view that the content and form of world information should be learned from the task outcome rather than predefined.

\section{Related Work}

\subsection{World Modeling for LLM Agents}

World models help LLM agents anticipate the consequences of actions~\citep{zhou2026concretereasoning},
supporting lookahead planning and action verification~\citep{gu2025webdreamer,chae2025webagents,deng2025simura,holt2026lwmplanner,liu2026itp,li2026word2world},
experience synthesis for agent training~\citep{xiao2026webworld,zuo2026qwen,chen2026dreamgym},
and continually updated world knowledge~\citep{zhang2026worldevolver,kim2025coex,zong2026evolvingworld}.
Most are trained to match real next observations through supervision or reinforcement learning~\citep{wu2025rlvrworld,yu2026rwml,zuo2026qwen}.

Other work predicts alternative forms of world information, such as 
abstract textual states~\citep{chen2026dreamgym}, state differences~\citep{chae2025webagents},
information the agent considers relevant~\citep{cai2026aawm},
and executable code~\citep{tang2024worldcoder,lehrach2026cwm,bai2026patchworld}.
Others optimize world-state predictions with task-guided preferences~\citep{wang2025d2po} or task rewards~\citep{wang2025vagen,xu2026envace},
but the content and form of the target remain predefined.
CoWISE instead starts from diverse descriptions of real transitions
and lets task performance decide which information to express and in what form.

\subsection{Agent--World Model Joint Training}

Existing work explores two forms of joint training for agents and world models~\citep{zong2026coevolution}.
Some methods maintain separate models~\citep{fang2025webevolver,liu2026comap},
while others train both roles within a shared backbone, allowing the agent to internalize the ability to predict action outcomes~\citep{zhang2026earlyexperience,zhang2026internalizing,chen2025spa}.
However, the world models are still supervised by real next states rather than by the agent's task outcome~\citep{yu2025dynathink,lu2026paw,wang2026roleagent}.
CoWISE instead rewards world-model predictions by this outcome,
so the two roles share one sense of what matters for the task.

\begingroup
\setlength{\abovedisplayskip}{4pt}
\setlength{\belowdisplayskip}{5pt}
\setlength{\abovedisplayshortskip}{3pt}
\setlength{\belowdisplayshortskip}{4pt}

\begin{figure*}[t]
\centering
\vspace{-0.2in}
\includegraphics[width=\textwidth]{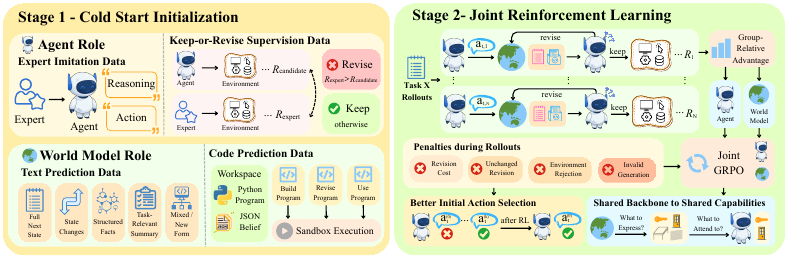}
\caption{Overview of CoWISE training. The cold start (left) teaches the agent to act and review and the world model to predict in diverse text and code forms. Joint RL (right) then updates both roles from the task outcome.}
\label{fig:pipeline}
\vspace{-0.15in}
\end{figure*}

\section{Preliminaries}
\label{sec:preliminaries}

\paragraph{Problem Setup.}
We consider an LLM agent that completes a task $x$ through multi-step interaction with an environment~\citep{liu2026planbench,liu2026costbench,liu2026adaplanbench,wang2026adaexplorebench}.
At step $t$, the agent receives an observation $o_t$ and conditions on a context $h_t$ consisting of the task and recent observations and actions.
It generates a textual action $a_t \sim \pi_\theta(\cdot \mid h_t)$, and the environment returns the next observation $o_{t+1}$.
Each episode yields a trajectory $\tau$ and a binary outcome $R(\tau) \in \{0, 1\}$ indicating task success.

\paragraph{Group Relative Policy Optimization.}
For each task, GRPO~\citep{shao2024deepseekmath} samples a group of $N$ trajectories $\{\tau_i\}_{i=1}^{N}$ and normalizes each outcome within the group:
\begin{equation}
A_i = \frac{R(\tau_i) - \operatorname{mean}\big(\{R(\tau_j)\}_{j=1}^{N}\big)}{\operatorname{std}\big(\{R(\tau_j)\}_{j=1}^{N}\big)}.
\label{eq:grpo_adv}
\end{equation}
All tokens generated in $\tau_i$ share $A_i$ and are optimized with a clipped surrogate objective regularized by the KL divergence from a reference policy.

\paragraph{World Models for LLM Agents.}
A world model predicts the expected outcome $e_t$ of action $a_t$ in context $h_t$, namely the next world state it leads to.
For LLM agents, it is typically instantiated either as a language model that generates the next observation, trained by likelihood~\citep{lu2026paw,liu2026itp} or by rewards on similarity to the real observation~\citep{yu2026rwml}, or as an executable program whose outputs are fitted to observed transitions~\citep{tang2024worldcoder,lehrach2026cwm,bai2026patchworld}.
In both cases, the prediction target is the real next observation.
In CoWISE, the world model keeps this predictive role, but $e_t$ is not tied to a predefined content or form: it can be written directly as text or obtained by executing code, and both are shaped by the agent's task outcome.

\section{CoWISE}
\label{sec:method}

CoWISE trains a single LLM $\pi_\theta$ as both the agent and the world model, distinguished only by role prompts.
Figure~\ref{fig:pipeline} gives an overview of its training.

\subsection{Rollout Procedure}
\label{sec:interaction}

Each rollout step has three parts: the agent proposes a candidate action, the world model predicts its outcome, and the agent keeps or revises it.

\paragraph{Candidate Action.}
At step $t$, the agent uses the default agent prompt, the same one used when it acts alone, to generate its reasoning and a candidate action \mbox{$a_t^{(0)} \sim \pi_\theta(\cdot \mid h_t)$}.

\paragraph{World-Model Prediction.}
Given the task, the current observation $o_t$, and a candidate action $a_t^{(k)}$, the world model predicts the outcome $e_t^{(k)}$ of the action.
It freely chooses the content and form of the prediction at every step, either writing it directly as text or obtaining it by executing code.

\textit{Text Prediction.}
The world model directly describes the predicted next state.
Its prompt suggests five forms: (i) the full next state, (ii) the incremental changes caused by the action, (iii) structured facts about relevant objects, properties, and relations, (iv) task-relevant summaries of the facts and task progress indicated by the outcome, and (v) a combination of these forms or a new form created by the world model.

\textit{Code Prediction.}
The next world state can also be predicted by code world models~\citep{chen2026codeworld,bai2026patchworld}.
To support code predictions, the world model is given a workspace $w_t$ consisting of a Python program and a JSON belief that carries information across steps.
The workspace remains in the input at every step, so that the world model can freely choose between code and text.
Initially, the program contains only empty function interfaces, such as those for updating the belief and predicting the next state (Appendix~\ref{app:workspace}), and the belief is null.
The world model may replace the program at any step.
By default, an executor runs the program to update the belief with $o_t$.
If the world model chooses to predict by code, the program further computes the next state of the candidate action, yielding a textual prediction $e_t^{(k)}$.

The world model generates a response
\begin{equation}
y_t^{(k)} \sim \pi_\theta\big(\cdot \mid x, o_t, w_t, a_t^{(k)}\big),
\end{equation}
and the prediction $e_t^{(k)}$ is either the text in $y_t^{(k)}$ or the output of the executor running the program.

\paragraph{Keep-or-Revise Decision.}
The agent then reviews the candidate action $a_t^{(k)}$ with its predicted outcome $e_t^{(k)}$:
\begin{equation}
\big(d_t^{(k)}, a_t^{(k+1)}\big) \sim \pi_\theta\big(\cdot \mid h_t, a_t^{(k)}, e_t^{(k)}\big),
\end{equation}
where $d_t^{(k)} \in \{\text{KEEP}, \text{REVISE}\}$ is its decision and $a_t^{(k+1)}$ is the revised action when $d_t^{(k)}$ is REVISE.
For a revised action, the world model again predicts its outcome, and the agent can revise at most $K$ times per step.
Only the final action is executed in the environment, and the workspace from the world model's prediction for this action is carried to the next step.
On HotpotQA, answer actions end the episode and are executed directly without prediction or review.
Since the agent decides which action to execute based on the world-model predictions, the task outcome reflects how useful these predictions are to the agent.

\subsection{Cold-Start Initialization}
\label{sec:cold_start}

Since reinforcement learning only reinforces behaviors the model already produces, we first fine-tune the backbone so that the agent can act and review and the world model can predict in diverse yet faithful forms.
The  data construction process and prompts are given in Appendix~\ref{app:cold_start_data}.

\paragraph{Agent Data.}
We build two types of data from expert trajectories as in COMAP~\citep{liu2026comap}.

\textit{Expert Imitation.}
The agent learns to output the expert reasoning and action at sampled steps.

\textit{Keep-or-Revise Decisions.}
The backbone proposes a candidate action at a sampled step, and two branches are continued by the backbone, one from the candidate and one from the expert action.
If the candidate is invalid or rejected by the environment, or if the expert branch obtains a higher return, the label is REVISE with the expert action as the revision.
Otherwise, the label is KEEP.
In these examples, the outcome $e_t$ is the real next world state that the candidate leads to in the environment.

\paragraph{World-Model Data.}
World-model targets are built from the real transitions $(o_t, a_t, o_{t+1})$ on these trajectories and cover six categories: the five text forms (i)--(v) in Section~\ref{sec:interaction}, and code predictions.

\textit{Text Predictions.}
We give a rewriting LLM, GPT-6 Luna~\citep{openai2026gpt6luna}, the task, the expert action sequence, and the real observations before and after each action, and prompt it to rewrite the next state observation into the five forms.

\textit{Code Predictions.}
To teach the world model to initialize, update, and directly use the program in its workspace, we prompt the rewriting LLM to construct three types of input-output pairs, which take (a) the initial scaffold and build a program from it, (b) an existing program with a relevant limitation and revise it, and (c) an existing program that suits the step and use it unchanged.
Each program is executed in a sandbox and reviewed against the real next state, and only those that run successfully with supported predictions are retained.

To let the world model freely choose between code and text at every step of a trajectory, whether its workspace is empty or not, we sample three equally sized groups of world-model data: (1) code predictions of the three types above, (2) text predictions with a non-empty workspace, and (3) text predictions from the initial empty workspace.

\paragraph{Training Objective.}
The agent data and world-model data are mixed, and the backbone is fine-tuned on them with the negative log-likelihood of the target responses.

\subsection{Joint Reinforcement Learning}
\label{sec:joint_rl}

The cold start gives the world model diverse expressions of world information without specifying which one to use.
Joint reinforcement learning then lets the task outcome make this choice while updating both roles.
For each task, we sample $N$ trajectories following Section~\ref{sec:interaction}.
Each generation of either role is a training sample, and each trajectory $\tau_i$ receives the advantage $A_i$ from Eq.~(\ref{eq:grpo_adv}).

\paragraph{Task Credit.}
Agent generations, which propose or review actions, receive the trajectory advantage, and world-model generations receive a scaled advantage when the agent reviews their predictions:
\begin{equation}
\makebox[0pt]{\raisebox{-0.6\baselineskip}{$\displaystyle \tilde{A}_g =
\begin{cases}
A_i, & \text{agent generation}, \\
\lambda A_i, & \text{reviewed world-model generation},
\end{cases}$}}
\label{eq:task_credit}
\end{equation}
where $g$ is a generation in $\tau_i$ and $\lambda \in (0, 1]$ scales the world-model credit.
Within a group, world-model predictions that help the agent keep good candidates or replace poor ones appear more often in successful trajectories and receive higher credit.
This credit alone encourages the world model to focus its predictions on what matters for the task, even without comparison to the real observation, and lets the task outcome select the content and form of its predictions.
As the agent improves, the world-model predictions useful to it also change, so the agent changes what the world model is trained for, not only the data it is trained on.

\paragraph{Rollout Penalties.}
We further apply four penalties during rollouts, starting with the most severe.
(1) \textit{Invalid generation}: a generation receives an advantage of $-1$ in place of its task credit if it is an agent output with an incorrect format or no usable action, or a world-model output with an incorrect format or a program that fails to run.
The other penalties subtract small values from the task credit.
(2) \textit{Environment rejection}: if the environment rejects the action executed at a step, all generations of both roles at that step are penalized, since neither role prevented it.
(3) \textit{Unchanged revision}: a REVISE that repeats the current candidate is penalized.
(4) \textit{Revision}: an agent generation whose candidate is replaced by a REVISE is penalized.
The last two penalties encourage the agent to propose a correct action at the first attempt, internalizing the ability to anticipate action outcomes rather than relying on repeated revisions.
The final advantage of $g$ is
\begin{equation}
\hat{A}_g =
\begin{cases}
-1, & \text{if } g \text{ is invalid}, \\
\tilde{A}_g - p_g, & \text{otherwise},
\end{cases}
\label{eq:credit}
\end{equation}
where $p_g \geq 0$ sums the last three penalties that apply to $g$, with values given in Appendix~\ref{app:hyperparameters}.

\paragraph{Joint Objective.}
Both roles are optimized with the GRPO objective in Section~\ref{sec:preliminaries}, using $\hat{A}_g$ as the advantage of every token in generation $g$ and the cold-start model as the KL reference.
To keep long trajectories, frequent revisions, or either role from dominating the update, the loss of each role is averaged over its tokens within each trajectory and then over the trajectories containing this role:
\begin{equation}
\mathcal{L}_r(\theta) = -\frac{1}{|\mathcal{T}_r|} \sum_{\tau \in \mathcal{T}_r} \frac{1}{|\mathcal{S}_{\tau, r}|} \sum_{(g, \ell) \in \mathcal{S}_{\tau, r}} f_{g,\ell}(\theta),
\end{equation}
\begin{align}
f_{g,\ell}(\theta) = {} & \min\big(\rho_{g,\ell} \hat{A}_g,\ \operatorname{clip}(\rho_{g,\ell}, 1 \pm \epsilon)\, \hat{A}_g\big) \nonumber \\
& - \beta\, \mathrm{KL}_{g,\ell},
\end{align}
where $\mathcal{T}_r$ is the set of trajectories containing role $r$, $\mathcal{S}_{\tau, r}$ is the set of tokens generated by role $r$ in $\tau$, $\rho_{g,\ell}$ is the probability ratio of token $\ell$ in generation $g$ between the current policy and the policy that sampled the rollouts, $\mathrm{KL}_{g,\ell}$ is its KL estimate, and the clipping range $\epsilon$ and KL coefficient $\beta$ are given in Appendix~\ref{app:hyperparameters}.
The losses of the two roles are summed with equal weight, $\mathcal{L}(\theta) = \mathcal{L}_{\text{agent}}(\theta) + \mathcal{L}_{\text{WM}}(\theta)$, so both roles update $\theta$ in one step.

\paragraph{Shared Capabilities.}
Sharing the backbone lets the agent not only internalize the ability to anticipate action outcomes, but also reuse what the world model learns about which world information matters for the task.
When choosing an action, the agent must locate this information in each real observation.
Because both roles update the same parameters, what the world model learns to express also shapes how the agent reads real observations.

\endgroup

\section{Experiments}

\begin{table*}[t]
\vspace{-0.2in}
\centering
\setlength{\tabcolsep}{2pt}
\renewcommand{\arraystretch}{0.9}
\resizebox{\textwidth}{!}{%
\begin{tabular}{llccccccccccc}
\toprule
\multirow{2}{*}{\textbf{Type}}
& \multirow{2}{*}{\textbf{Method}}
& \multicolumn{3}{c}{\textbf{ALFWorld (AW)}}
& \multicolumn{3}{c}{\textbf{ScienceWorld (SW)}}
& \multicolumn{2}{c}{\textbf{WebShop (WS)}}
& \multicolumn{2}{c}{\textbf{HotpotQA (HP)}}
& \multirow{2}{*}{\textbf{Avg.}} \\
\cmidrule(lr){3-5}
\cmidrule(lr){6-8}
\cmidrule(lr){9-10}
\cmidrule(lr){11-12}
& & \textit{Seen} & \textit{Unseen} & \textit{Overall} & \textit{Seen} & \textit{Unseen} & \textit{Overall} & \textit{Score} & \textit{Success} & \textit{EM} & \textit{F1} & \\
\midrule

\rowcolor{gray!12}
\multicolumn{13}{c}{\textit{\textbf{API-Called Models}}} \\
\midrule

GPT-6 Sol
& /
& 90.71 & 89.55 & 90.15 & 85.57 & 81.52 & 83.46 & 44.76 & 27.34 & 46.09 & 60.22 & 61.76 \\
GPT-6 Luna
& /
& 64.29 & 67.16 & 65.69 & 74.23 & 73.93 & 74.07 & 44.52 & 24.22 & 39.06 & 55.79 & 50.76 \\
DeepSeek V4.1 Flash
& /
& 68.57 & 76.87 & 72.63 & 84.02 & 80.09 & 81.98 & 53.40 & 27.34 & 47.66 & 62.85 & 57.40 \\
DeepSeek V4 Pro
& /
& 65.71 & 67.16 & 66.42 & 73.20 & 76.30 & 74.81 & 49.09 & 23.44 & 46.88 & 61.52 & 52.89 \\
\midrule

\rowcolor{gray!12}
\multicolumn{13}{c}{\textit{\textbf{Backbone Model: Qwen2.5-7B-Instruct}}\hspace{0.4em}\protect\qwenicon} \\
\midrule

\multirow{4}{*}{Prompting\hspace{0.4em}\protect\prompticon}
& /
& 13.57 & 10.45 & 12.04 & 5.67 & 6.64 & 6.17 & 10.59 & 5.47 & 21.09 & 29.63 & 11.19 \\
& CoT
& 29.29 & 29.85 & 29.56 & 6.70 & 6.16 & 6.42 & 32.75 & 11.72 & 29.69 & 41.09 & 19.35 \\
& ReAct
& 27.14 & 33.58 & 30.29 & 11.86 & 8.53 & 10.12 & 30.11 & 13.28 & 37.50 & 47.03 & 22.80 \\
& Reflexion
& 44.29 & 42.54 & 43.43 & 19.07 & 12.32 & 15.56 & 43.19 & 18.75 & 40.63 & 48.16 & 29.59 \\
\midrule

\multirow{7}{*}{Training\hspace{0.4em}\protect\trainicon}
& WKM
& 77.86 & 72.39 & 75.18
& 41.75 & 33.65 & 37.53
& 76.12 & 53.91 & 38.28 & 49.48 & 51.23 \\
& COMAP
& 91.43 & 84.33 & 87.96
& 42.27 & 41.23 & 41.73
& 83.00 & 61.72 & 43.75 & 54.66 & 58.79 \\
& GRPO
& 74.29 & 70.90 & 72.63 & 56.70 & 45.97 & 51.11 & 85.84 & 71.88 & 46.88 & 58.36 & 60.63 \\
& GiGPO
& 93.57 & 86.57 & 90.15 & 63.92 & 50.71 & 57.04 & 84.90 & 73.44 & 42.97 & 55.80 & 65.90 \\
& GRPO + PaW
& 76.43 & 80.60 & 78.47 & 59.79 & 48.34 & 53.83 & 87.81 & 76.56 & 46.88 & 57.73 & 63.94 \\
& GiGPO + PaW
& 89.29 & 87.31 & 88.32 & 62.37 & 54.03 & 58.02 & 85.96 & 75.00 & 39.06 & 53.02 & 65.10 \\
\rowcolor{blue!8}
& \textbf{CoWISE (Ours)}
& \textbf{97.86} & \textbf{88.06} & \textbf{93.07}
& \textbf{67.53} & \textbf{67.77} & \textbf{67.65}
& \textbf{92.38} & \textbf{85.16} & \textbf{49.22} & \textbf{61.95} & \textbf{73.78} \\
\midrule

\rowcolor{gray!12}
\multicolumn{13}{c}{\textit{\textbf{Backbone Model: Qwen3.5-9B}}\hspace{0.4em}\protect\qwenicon} \\
\midrule

\multirow{5}{*}{Prompting\hspace{0.4em}\protect\prompticon}
& /
& 22.86 & 21.64 & 22.26 & 27.84 & 23.70 & 25.68 & 42.48 & 15.63 & 35.16 & 48.41 & 24.68 \\
& CoT
& 39.29 & 35.82 & 37.59 & 36.08 & 21.80 & 28.64 & 46.18 & 17.19 & 37.50 & 49.65 & 30.23 \\
& Native Thinking
& 41.43 & 43.28 & 42.34 & 44.33 & 40.76 & 42.47 & 51.44 & 18.75 & 44.53 & 55.92 & 37.02 \\
& ReAct
& 45.00 & 39.55 & 42.34 & 19.59 & 16.59 & 18.02 & 45.50 & 28.91 & 38.28 & 47.76 & 31.89 \\
& Reflexion
& 59.29 & 52.24 & 55.84 & 37.63 & 28.91 & 33.09 & 55.26 & 35.94 & 51.56 & 60.71 & 44.11 \\
\midrule

\multirow{7}{*}{Training\hspace{0.4em}\protect\trainicon}
& WKM
& 76.43 & 73.88 & 75.18
& 56.70 & 44.08 & 50.12
& 78.98 & 57.81 & 45.31 & 57.75 & 57.11 \\
& COMAP
& 85.71 & 83.58 & 84.67
& 58.25 & 54.50 & 56.30
& 84.65 & 67.19 & 46.09 & 58.44 & 63.56 \\
& GRPO
& 77.86 & 76.87 & 77.37 & 74.23 & 63.98 & 68.89 & 82.81 & 73.44 & 50.00 & 62.26 & 67.43 \\
& GiGPO
& 90.00 & 89.55 & 89.78 & 73.20 & 63.98 & 68.40 & 90.88 & 80.47 & 51.56 & 64.50 & 72.55 \\
& GRPO + PaW
& 77.14 & 79.85 & 78.47 & 70.10 & 68.72 & 69.38 & 86.26 & 75.00 & 48.44 & 63.18 & 67.82 \\
& GiGPO + PaW
& 88.57 & 85.07 & 86.86 & 75.77 & 72.04 & 73.83 & 93.06 & 83.59 & 47.66 & 62.53 & 72.99 \\
\rowcolor{blue!8}
& \textbf{CoWISE (Ours)}
& \textbf{93.57} & \textbf{91.79} & \textbf{92.70}
& \textbf{77.32} & \textbf{79.62} & \textbf{78.52}
& \textbf{95.55} & \textbf{88.28} & \textbf{54.69} & \textbf{69.87} & \textbf{78.55} \\
\bottomrule
\end{tabular}%
}
\vspace{-0.05in}
\caption{Results on four benchmarks. AW and SW report success rates, WS reports task score and success rate, and HP reports exact match (EM) and F1, all in percent. \prompticon\ and \trainicon\ mark prompting and training-based methods. Avg. averages AW and SW overall success, WS success, and HP EM. The best result for each backbone is in \textbf{bold}.}
\vspace{-0.2in}
\label{tab:main_results}
\end{table*}

\subsection{Experimental Settings}

\paragraph{Benchmarks.}
We evaluate CoWISE on four representative interactive-agent benchmarks: \textbf{ALFWorld (AW)}~\citep{shridhar2021alfworld} for text-based household planning, \textbf{ScienceWorld (SW)}~\citep{wang2022scienceworld} for multi-step scientific reasoning, \textbf{WebShop (WS)}~\citep{yao2022webshop} for e-commerce navigation over long and noisy web pages, and \textbf{HotpotQA (HP)}~\citep{yang2018hotpotqa} for retrieval-based multi-hop question answering. Descriptions and test set sizes are given in Appendix~\ref{app:benchmarks}.

\paragraph{Models.}
We evaluate GPT-6 Sol~\citep{openai2026gpt6sol}, GPT-6 Luna~\citep{openai2026gpt6luna}, DeepSeek V4.1 Flash~\citep{deepseekai2026deepseekv41flash}, and DeepSeek V4 Pro~\citep{deepseekai2026deepseekv4} through API calls without parameter updates. For CoWISE and the trainable baselines, we use Qwen2.5-7B-Instruct~\citep{qwen2025qwen25technicalreport} and Qwen3.5-9B~\citep{qwen35blog} as backbones. Training and inference settings are given in Appendix~\ref{app:hyperparameters}, and the training and inference costs in Appendix~\ref{app:training_cost}.

\paragraph{Baseline Methods.}
Our prompting baselines include direct prompting, CoT~\citep{wei2022chain}, ReAct~\citep{yao2023react}, and Reflexion~\citep{shinn2023reflexion}, with native thinking additionally evaluated for Qwen3.5-9B. Training-based baselines include GRPO~\citep{shao2024deepseekmath} and GiGPO~\citep{feng2025gigpo}, as well as GRPO + PaW and GiGPO + PaW, which incorporate auxiliary world-model supervision~\citep{lu2026paw}. We also compare with world-model-based agent methods WKM~\citep{qiao2024wkm} and COMAP~\citep{liu2026comap}. Details of these baselines are given in Appendix~\ref{app:baselines}.

\paragraph{Inference.}
By default, CoWISE uses the full interaction between the agent and the world model, with at most three revisions per step.

\subsection{Main Results}
\label{sec:main_results}

Table~\ref{tab:main_results} compares CoWISE with all baselines on the four benchmarks.

\textbf{(1) CoWISE consistently outperforms all baselines.} It achieves the best results on all benchmarks with both backbones, raising the average over the strongest baseline by 7.9 and 5.6 points with Qwen2.5-7B-Instruct and Qwen3.5-9B, respectively. The gains are largest on ScienceWorld and WebShop, where ScienceWorld tasks require long interactions and WebShop pages are long and noisy, so much of each observation is irrelevant. This matches our motivation, since learning which world information matters helps most when the relevant information is hard to find.

\textbf{(2) Adding a world model alone does not bring such gains.} PaW trains the world model within the same backbone to predict the real next observation, and adding it to GRPO or GiGPO yields small and inconsistent gains. WKM and COMAP, which also use world models, even fall below GRPO on average. In contrast, CoWISE builds on the same group-relative advantage as GRPO but improves over it by a large margin with both backbones. This suggests that the benefit comes from letting the task outcome determine what the world model learns.

\textbf{(3) With only 7B or 9B parameters, CoWISE outperforms many frontier API-called models.} With both backbones, it surpasses all API-called models on ALFWorld, WebShop, and HotpotQA as well as on average, and trails only on ScienceWorld. It is the only method that beats all API-called models on ALFWorld with both backbones. This suggests that learning which world information matters lets even a small model act better than frontier models in interactive environments.

\begin{figure*}[t]
\centering
\vspace{-0.3in}
\includegraphics[width=0.9\textwidth]{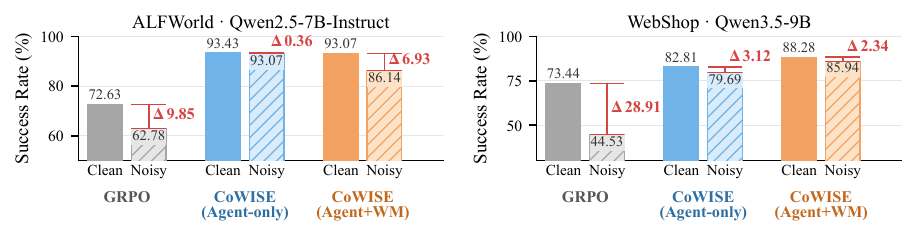}
\vspace{-0.1in}
\caption{Success rates (\%) of GRPO and CoWISE with clean and noisy observations. Agent-only lets the agent act alone, and Agent+WM uses world-model predictions with up to three revisions per step. $\Delta$ is the drop under noise.}
\vspace{-0.15in}
\label{fig:observation_noise}
\end{figure*}

\begin{table}[t]
\centering
\small
\setlength{\tabcolsep}{3pt}
\renewcommand{\arraystretch}{0.9}
\begin{tabular}{@{}lccccc@{}}
\toprule
\multirow{3}{*}{\textbf{Benchmark}}
& \multirow{3}{*}{\textbf{GRPO}}
& \multicolumn{4}{c}{\textbf{CoWISE (Ours)}} \\
\cmidrule(lr){3-6}
& & \multirow{2}{*}{Agent-only} & \multicolumn{3}{c}{Agent+World Model} \\
\cmidrule(lr){4-6}
& & & R1 & R2 & R3 \\
\midrule
\multicolumn{6}{c}{\textit{\textbf{Qwen2.5-7B-Instruct}}} \\
\midrule
ALFWorld & 72.63 & 93.43 & 93.80 & 94.16 & 93.07 \\
ScienceWorld & 51.11 & 60.99 & 66.17 & 67.16 & 67.65 \\
WebShop & 71.88 & 85.16 & 83.59 & 85.16 & 85.16 \\
HotpotQA & 46.88 & 47.66 & 49.22 & 48.44 & 49.22 \\
\midrule
\multicolumn{6}{c}{\textit{\textbf{Qwen3.5-9B}}} \\
\midrule
ALFWorld & 77.37 & 91.97 & 91.24 & 92.34 & 92.70 \\
ScienceWorld & 68.89 & 75.56 & 75.06 & 76.30 & 78.52 \\
WebShop & 73.44 & 82.81 & 85.94 & 87.50 & 88.28 \\
HotpotQA & 50.00 & 54.69 & 53.91 & 53.91 & 54.69 \\
\bottomrule
\end{tabular}
\normalsize
\caption{Results (\%) of CoWISE with and without world-model predictions at test time, compared with GRPO. R$k$ allows up to $k$ revisions per step. HotpotQA reports EM, and the others report overall success.}
\vspace{-0.15in}
\label{tab:inference_settings}
\end{table}

\begin{figure}[t]
\centering
\includegraphics[width=0.95\columnwidth]{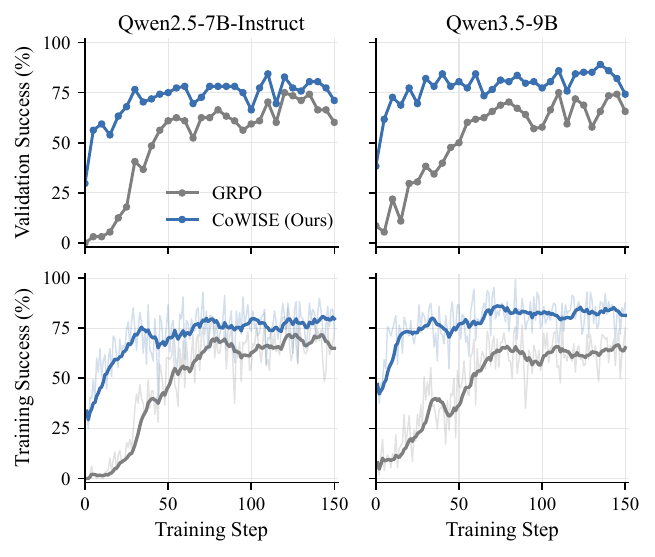}
\vspace{-0.15in}
\caption{Validation (top) and training (bottom) success rates of GRPO and CoWISE on WebShop. Validation runs 128 tasks every 5 steps. Training success is over the 128 rollouts per step, with a 10-step moving average.}
\vspace{-0.1in}
\label{fig:training_dynamics}
\end{figure}

\begin{figure*}[t]
\vspace{-0.2in}
\centering
\includegraphics[width=\textwidth]{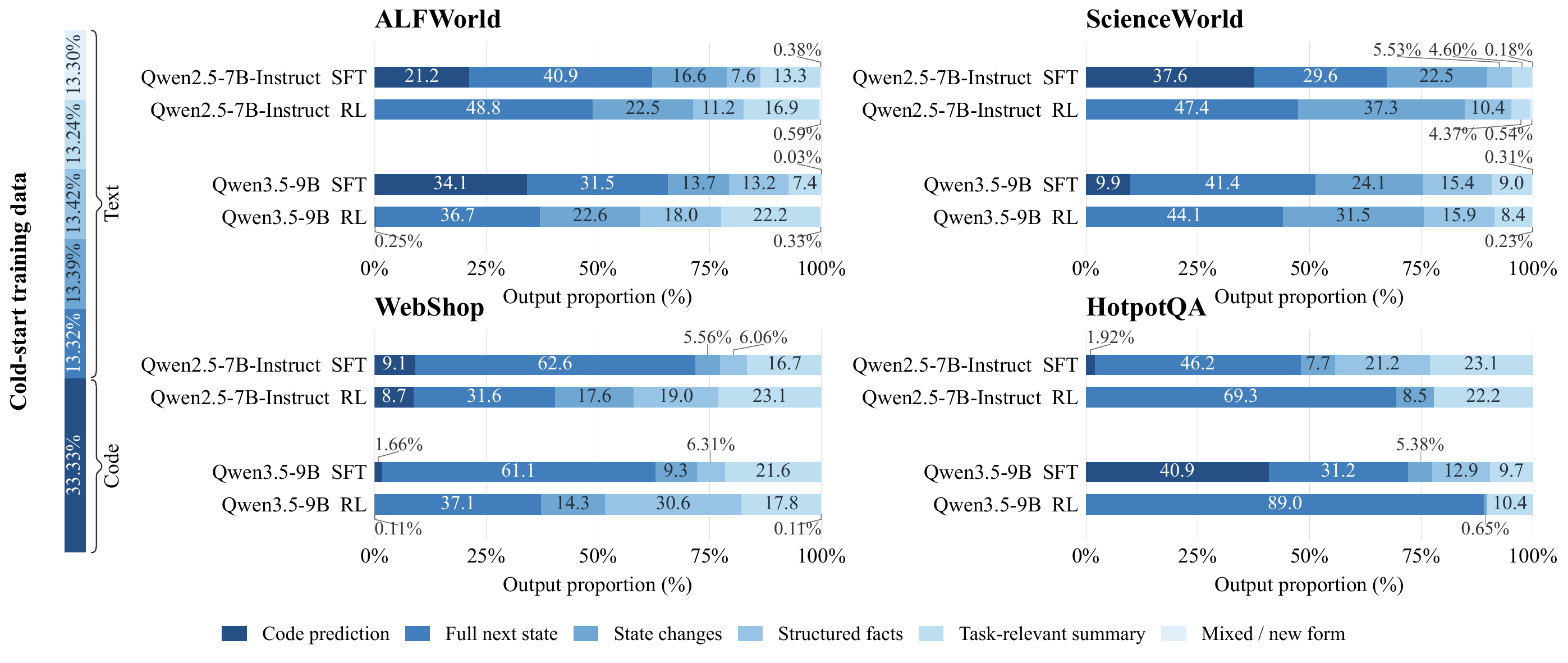}
\vspace{-0.3in}
\caption{Forms of world-model predictions. The left bar shows the cold-start training data averaged over eight settings. Each panel shows all world-model predictions in successful trajectories after SFT and RL.}
\vspace{-0.1in}
\label{fig:wm_output_formats}
\end{figure*}

\subsection{What the Agent Learns}
\label{sec:agent_learns}

\paragraph{Acting Without the World Model.}
To verify that the gains of CoWISE do not come from test-time revisions, and to examine whether the agent internalizes the world model's ability to anticipate action outcomes, we let the agent act alone, directly executing its action. We compare it with joint inference (Table~\ref{tab:inference_settings}). Acting alone retains most of CoWISE's gains over GRPO, and in several settings even matches or exceeds joint inference. This shows that the agent has largely internalized this ability during joint training and can act well alone.

\paragraph{Robustness to Observation Noise.}
\label{sec:observation_noise}
To examine whether the agent internalizes the world model's understanding of which world information matters and uses it to locate task-relevant information in real observations, we add noise to the observations at test time and check whether the agent remains robust. The noise looks related to the task but is useless. On ALFWorld, we add descriptions of wall pictures showing the task object. On WebShop, we add similar products that exceed the price limit and cannot be clicked. All methods see identical noise, and in joint inference the world model also sees the noisy observations (Appendix~\ref{app:observation_noise}). As shown in Figure~\ref{fig:observation_noise}, the noise sharply reduces the success rate of GRPO, by nearly 29 points on WebShop, while the CoWISE agent alone is barely affected and joint inference also stays more robust. This suggests that the agent has learned from joint training which information matters, and ignores such noise.

\paragraph{Training Dynamics.}
\label{sec:training_dynamics}

To verify that the gains of CoWISE are stable throughout training rather than tied to a selected checkpoint, we track the validation and training success rates of GRPO and CoWISE on WebShop (Figure~\ref{fig:training_dynamics}). With both backbones, CoWISE rises quickly and stays above GRPO throughout. Although CoWISE starts higher owing to the cold start, the gap persists after GRPO converges, with GRPO remaining about 10--15 points lower in validation success rate. The training success rate shows the same trend, confirming that CoWISE improves steadily.

\subsection{What the World Model Learns}
\label{sec:wm_output_formats}

To examine which content and form of world information the task outcome selects, we classify world-model predictions in successful trajectories after the cold start (SFT) and joint RL (Figure~\ref{fig:wm_output_formats}), with details in Appendix~\ref{app:wm_analysis}.

After the cold start, the world model largely follows its diverse training mixture and uses code in several settings. Joint RL reshapes this distribution. Code predictions almost disappear in most settings, as programs often fail and get penalized whereas text rarely fails to parse. The world model thus settles on the forms favored by the task outcome rather than reproducing the cold-start mixture.

Among text predictions, the preferred forms vary across environments but agree across backbones. On ScienceWorld, where tasks involve changing object states, the world model mainly predicts the full next state and state changes. On WebShop, where the agent checks product attributes against the instruction, structured facts and task-relevant summaries take a larger share. On HotpotQA, the full next state dominates, as the retrieved passage itself carries the needed information. ALFWorld keeps a balanced mixture. Since both backbones arrive at similar choices in each environment, these preferences depend mainly on the environment, supporting our view that they should be learned from the task outcome rather than predefined.

\begin{table}[t]
\centering
\small
\setlength{\tabcolsep}{3pt}
\renewcommand{\arraystretch}{0.9}
\begin{tabular}{@{}lccccc@{}}
\toprule
\multirow{2}{*}{\textbf{Variant}}
& \multicolumn{3}{c}{\textbf{ALFWorld}}
& \multicolumn{2}{c}{\textbf{WebShop}} \\
\cmidrule(lr){2-4}\cmidrule(lr){5-6}
& Seen & Unseen & All & Score & Succ. \\
\midrule
Full CoWISE & \textbf{97.86} & \textbf{88.06} & \textbf{93.07} & \textbf{95.55} & \textbf{88.28} \\
w/o Shared Backbone & 95.00 & 84.33 & 89.78 & 92.84 & 82.81 \\
w/o Diverse WM & 95.00 & 85.07 & 90.15 & 91.17 & 78.91 \\
w/o WM Task Reward & 94.29 & 85.07 & 89.78 & 92.98 & 79.69 \\
w/o Joint RL & 83.57 & 73.13 & 78.47 & 70.69 & 44.53 \\
\bottomrule
\end{tabular}
\caption{Ablation results (\%) on ALFWorld (Qwen2.5-7B-Instruct) and WebShop (Qwen3.5-9B).}
\vspace{-0.2in}
\label{tab:reward_ablation}
\end{table}

\subsection{Ablation Study}
\label{sec:ablation}

To verify the contribution of each design, we remove them one at a time on ALFWorld and WebShop, using joint inference with up to 3 revisions per step (Table~\ref{tab:reward_ablation}). \textit{w/o Shared Backbone} uses separate models for the two roles. \textit{w/o Diverse WM} trains the world model to only predict the real next observation. \textit{w/o WM Task Reward} removes the reward for world-model generations. \textit{w/o Joint RL} evaluates the cold-start model.

Separate models perform worse on both benchmarks, showing that the agent benefits from sharing parameters with the world model, as observed in Section~\ref{sec:agent_learns}. Removing either the diverse forms or the world-model reward hurts performance, especially on WebShop. Without diverse forms, the world model can only reproduce the real observation, and without the reward, the task outcome no longer shapes its predictions. These results show that the gains require both a broad space of expressions and the task outcome to select among them, consistent with Sections~\ref{sec:main_results} and~\ref{sec:wm_output_formats}. Removing joint RL causes the largest drop, since the cold start alone does not teach either role which world information matters. 

\section{Conclusion}
\label{sec:conclusion}

We presented CoWISE, which jointly trains an LLM agent and a world model in one backbone, teaching the world model diverse text and code forms in a cold start and letting the agent's task outcome select among them.
Across four benchmarks, CoWISE outperforms all baselines and many frontier API-called models using only 7B and 9B backbones.
Analyses show that the agent internalizes the abilities of the world model, performing well alone and under noisy observations.
Across environments, the world model favors different forms, yet both backbones show similar preferences in each, suggesting that the task outcome indeed selects how world information is expressed.

\clearpage
\section*{Limitations}

Our experiments only cover four text-based environments.
However, CoWISE does not depend on a particular form of world-model predictions, so future work can extend it to multimodal environments with visual observations.
We also only evaluate 7B and 9B backbones due to limited compute.
Since the gains are consistent across the two backbones and even the 7B model surpasses many frontier API-called models, we expect CoWISE to also benefit larger models, which we leave for future work.
Finally, since our backbones are relatively small, we use a stronger LLM, GPT-6 Luna, to rewrite real transitions into diverse forms to ensure the quality of the cold-start data.
The rewriting follows the forms specified in our prompts rather than relying on the diversity of GPT-6 Luna itself, and CoWISE also outperforms GPT-6 Luna after training.
When the backbone being trained is strong enough to perform such rewriting, it can generate these forms itself, removing this dependency.

\section*{Ethics Statement}

All four benchmarks are publicly available and are used for research purposes only.
They contain no personal information, and our work involves no human subjects or annotators.
The cold-start data is built by rewriting transitions from these benchmarks with GPT-6 Luna and contains no private data.
All experiments run in simulated environments, so the agent never acts on real websites or services.

\bibliography{cowise}

\newpage
\appendix

\begin{center}
    {\Large\textbf{Appendices}}
\end{center}

\section{Workspace Scaffold}
\label{app:workspace}

Following PatchWorld~\citep{bai2026patchworld}, the program in the world-model workspace defines the interfaces shown below.
By default, before every prediction, the executor calls \texttt{init\_belief} when the belief is null, and then \texttt{correct\_belief} whenever the belief is initialized.
For code predictions, it additionally calls \texttt{predict\_belief} and \texttt{readout\_observation}.
\texttt{parse\_observation} is called by the program when needed.

{\scriptsize
\begin{verbatim}
def parse_observation(observation):
    # Extract structured information from an
    # observation. Called by the program when needed,
    # not separately by the executor.
    return {}

def init_belief():
    # Create and return the belief when initialization
    # is implemented. None means initialization is not
    # yet available.
    return None

def correct_belief(belief, observation):
    # Update belief using the current observation.
    # Call parse_observation when useful; observation
    # may be None.
    return belief

def predict_belief(belief, action):
    # Predict the world state after the proposed action.
    # None means no code prediction is available.
    return None

def readout_observation(predicted_belief, action):
    # Express the predicted world state as feedback
    # text for the agent.
    return ""
\end{verbatim}
}

\section{Cold-Start SFT Data}
\label{app:cold_start_data}

This section describes the construction of the cold-start SFT data and gives an example of each data category.

\subsection{Expert Trajectories}

For ALFWorld, ScienceWorld, and WebShop, we use the expert trajectories on the training split released by ETO~\citep{song2024eto}.
For HotpotQA, which we additionally include following GiGPO~\citep{feng2025gigpo}, we let GPT-6 Luna answer training questions through search rather than from its own knowledge.
We keep the trajectories whose final answer exactly matches the gold answer and that perform at least one search instead of answering directly as expert trajectories, so that the data includes examples of how to search.

\subsection{Agent Data}

Following COMAP~\citep{liu2026comap}, we construct the two categories of agent data from steps randomly sampled from the expert trajectories, independently for each category.
The environment state before a sampled step is obtained by replaying the preceding expert actions, and the history in the agent prompt contains the expert reasoning and actions of these steps.
Executing an action from this state gives its real next state.
The agent prompt follows GiGPO~\citep{feng2025gigpo}.

\paragraph{Expert Imitation.}
The input is the agent prompt at the sampled step, and the target is the expert reasoning and action in the format ``\texttt{Thought:\ <reasoning> \textbackslash nAction:\ <action>}''.

\paragraph{Keep-or-Revise Decisions.}
These examples are collected with the branch comparison described in Section~\ref{sec:cold_start}.
Both branches are continued with the same sampling seeds until the episode ends or reaches the step limit, and the return of a branch is the task score at its end.
Candidates that cannot be parsed or are rejected by the environment are labeled REVISE without continuing the branches, and candidates identical to the expert action are labeled KEEP without rollout.

Each example is built from the agent prompt by replacing its final instruction with a review instruction, which shows the candidate action and its real next state as the outcome.
If the candidate cannot be parsed, \texttt{Invalid format.} is shown as the outcome and its raw output in place of the action.
The target is ``\texttt{Decision:\ KEEP}'' for KEEP and ``\texttt{Decision:\ REVISE \textbackslash nAction:\ <expert action>}'' for REVISE, without reasoning.
Expert actions, branch returns, and label reasons never appear in the input.

\subsection{World-Model Data}

\paragraph{Text Predictions.}
For each transition, the rewriting LLM rewrites the next state observation into the five text forms in a single response, using the prompt in Figures~\ref{fig:prompt_text} and~\ref{fig:prompt_text_cont}.

\paragraph{Code Predictions.}
\textit{Construction.}
For each transition, we prompt the rewriting LLM to construct a code example of each of the three types, using the prompt in Figures~\ref{fig:prompt_code} and~\ref{fig:prompt_code_cont}.
For each code example, it needs to generate both the workspace before the step and the program after the step.
If the program cannot compute the next state from the information available before the action, for example the contents of a room the agent has not visited, the rewriting LLM marks the example as text only, and the program is used only to update the belief.

\textit{Filtering.}
All code examples are executed in a sandbox, and those that raise an error, exceed the time limit, or yield an empty code prediction are discarded.
The rewriting LLM then reviews each code prediction against the real next state, and discards it if it contradicts the real next state or relies on facts revealed after the action.

\paragraph{Data Groups.}
We sample 3,000 examples from each of three groups: (1) code predictions of the three types, taken from the retained code examples not marked as text only, (2) text predictions with a non-empty workspace, which pair the workspace of each retained code example with each of the five text forms, and (3) text predictions from the initial empty workspace, which pair the initial scaffold and a null belief with each of the five text forms.

\subsection{Data Examples}

Figures~\ref{fig:example_expert} to~\ref{fig:example_wm_code_cont2} show one example of each data category, taken from WebShop for Qwen3.5-9B.

\section{Implementation Details}
\label{app:hyperparameters}

\begin{table}[t]
\centering
\small
\setlength{\tabcolsep}{4pt}
\begin{tabular}{@{}ll@{}}
\toprule
\textbf{Hyperparameter} & \textbf{Value} \\
\midrule
\multicolumn{2}{@{}l}{\textit{Cold start}} \\
Expert imitation examples & 3,000 \\
Keep-or-revise examples & 3,000 \\
World-model examples & 9,000 \\
Fine-tuning & Full parameters \\
Epochs & 3 \\
Batch size & 120 \\
Learning rate & $1\times10^{-5}$ \\
\midrule
\multicolumn{2}{@{}l}{\textit{Joint reinforcement learning}} \\
Training steps & 150 \\
Tasks per step & 16 \\
Trajectories per task $N$ & 8 \\
Learning rate & $1\times10^{-6}$ \\
Clip ratio $\epsilon$ & 0.2 \\
KL coefficient $\beta$ & 0.01 \\
Entropy coefficient & 0.001 \\
Gradient clipping & 1.0 \\
Maximum revisions $K$ & 3 \\
World-model credit scale $\lambda$ & 0.25 \\
Invalid generation penalty & 1 \\
Environment rejection penalty & 0.1 \\
Unchanged revision penalty & 0.1 \\
Revision penalty & 0.02 \\
\bottomrule
\end{tabular}
\caption{Hyperparameters of CoWISE, shared across benchmarks and backbones.}
\vspace{-0.2in}
\label{tab:hyperparameters}
\end{table}

Table~\ref{tab:hyperparameters} lists the hyperparameters of CoWISE, which are shared across all benchmarks and backbones.
Since world-model generations affect the task outcome only indirectly through the agent's decisions, we use a smaller credit scale $\lambda = 0.25$.
The cold-start checkpoint used to initialize reinforcement learning is selected on the validation set.
Group advantages are normalized by the standard deviation as in Eq.~(\ref{eq:grpo_adv}), and no KL penalty is added to the reward.

\paragraph{Input and Output Settings.}
We follow the evaluation setup of GiGPO~\citep{feng2025gigpo} for the maximum number of steps and the history length.
An episode ends after at most 50 steps on ALFWorld, 15 steps on WebShop, and 4 steps on HotpotQA.
The agent sees the 2 most recent steps on ALFWorld and WebShop and the 4 most recent steps on HotpotQA, and the world model sees no history.
World-model predictions and agent revisions within a step are not kept in the history.
ScienceWorld is not included in GiGPO, so we follow ETO~\citep{song2024eto} and use the step limit of each task, ranging from 10 to 120.
Its history keeps the most recent steps that fit within an input limit of 2,048 tokens.
Both the agent and the world model generate at most 1,024 tokens per call.
All other inference hyperparameters, such as the sampling temperature, follow the default setting of each model.

\paragraph{API-Called Models.}
All API-called models act as the agent alone with the direct prompt.
GPT-6 Sol and GPT-6 Luna use medium reasoning effort with up to 8,192 output tokens.
DeepSeek V4.1 Flash and DeepSeek V4 Pro use their native thinking mode with up to 16,384 output tokens, including the reasoning.
GPT-6 Luna uses the same setting when rewriting the cold-start data.

\paragraph{Reasoning Format.}
CoWISE and all training-based baselines reason in a prompted thought before each action.
Qwen3.5-9B also supports native thinking, but its thinking traces are much longer and would make RL training too costly.
Following COMAP~\citep{liu2026comap}, we therefore use prompted thinking and disable native thinking during training.
The Native Thinking baseline in Table~\ref{tab:main_results} uses the same settings except for a larger output limit of 32,768 tokens.

\paragraph{Hyperparameter Sensitivity.}
\begin{table}[t]
\centering
\small
\setlength{\tabcolsep}{3.5pt}
\renewcommand{\arraystretch}{0.95}
\begin{tabular}{@{}lcc@{}}
\toprule
\textbf{Setting} & \textbf{ALFWorld} & \textbf{WebShop} \\
\midrule
GRPO & 72.6 & 73.4 \\
$\lambda = 0$ (w/o WM Task Reward) & 89.8 & 79.7 \\
$\lambda = 0.25$ (Default) & 93.1 & \textbf{88.3} \\
$\lambda = 0.5$ & 93.1 & 86.7 \\
$\lambda = 1.0$ & \textbf{93.8} & 85.9 \\
\bottomrule
\end{tabular}
\caption{Success rates (\%) across different values of the world-model credit scale $\lambda$ on ALFWorld (Qwen2.5-7B-Instruct) and WebShop (Qwen3.5-9B).}
\vspace{-0.2in}
\label{tab:lambda_sensitivity}
\end{table}

Table~\ref{tab:lambda_sensitivity} evaluates CoWISE across different values of the world-model credit scale $\lambda \in \{0, 0.25, 0.5, 1.0\}$ under the same settings as Table~\ref{tab:reward_ablation}.
Removing the world-model task credit ($\lambda = 0$) clearly lowers performance on both benchmarks, confirming the role of task-driven world-model updates.
Across $\lambda$ from $0.25$ to $1.0$, CoWISE performs stably and consistently outperforms both GRPO and $\lambda = 0$, showing that it is insensitive to the choice of $\lambda$.

\section{Benchmark Details}
\label{app:benchmarks}

Table~\ref{tab:benchmarks} describes the four benchmarks and the number of test tasks used in our evaluation.

\begin{table*}[t]
\centering
\small
\begin{tabular}{@{}lp{0.62\textwidth}l@{}}
\toprule
\textbf{Benchmark} & \textbf{Description} & \textbf{Test Tasks} \\
\midrule
ALFWorld & The agent completes household tasks in simulated text homes, such as finding, cleaning, or heating objects. It must plan over many steps while seeing only part of the home at a time. & Seen 140, Unseen 134 \\
\midrule
ScienceWorld & The agent performs elementary science experiments in a text environment, such as measuring temperature or changing the state of matter. Tasks are long and require gathering information, using tools, and running experiments in the right order. & Seen 194, Unseen 211 \\
\midrule
WebShop & The agent searches and browses a simulated shopping website to buy a product that matches a user instruction. Pages are long and noisy, and the agent must compare product attributes and options before buying. & 128 \\
\midrule
HotpotQA & The agent answers multi-hop questions by searching a Wikipedia corpus. It must find and combine evidence from several documents within a few search steps. & 128 \\
\bottomrule
\end{tabular}
\caption{Descriptions and number of test tasks of each benchmark.}
\vspace{-0.2in}
\label{tab:benchmarks}
\end{table*}

\section{Training and Inference Cost}
\label{app:training_cost}

\subsection{Training Cost}

\begin{table}[t]
\centering
\fontsize{9.5}{11.4}\selectfont
\setlength{\tabcolsep}{3.5pt}
\begin{tabular}{@{}llcccc@{}}
\toprule
\textbf{Setting} & \textbf{Method} & \textbf{SFT} & \textbf{RL} & \textbf{Total} & \textbf{GPU-h} \\
\midrule
\multirow{2}{*}{\shortstack[l]{ALFWorld\\Qwen2.5-7B}}
& GRPO   & --     & 23.1 h & 23.1 h & 92.6 \\
& CoWISE & 0.35 h & 23.7 h & 24.0 h & 96.1 \\
\midrule
\multirow{2}{*}{\shortstack[l]{WebShop\\Qwen3.5-9B}}
& GRPO   & --     & 18.2 h & 18.2 h & 72.8 \\
& CoWISE & 0.76 h & 24.0 h & 24.8 h & 99.2 \\
\bottomrule
\end{tabular}
\caption{Training cost of GRPO and CoWISE on 4 GPUs. GPU-h is the total wall-clock time multiplied by the number of GPUs.}
\vspace{-0.2in}
\label{tab:training_cost}
\end{table}

Table~\ref{tab:training_cost} compares the training cost of GRPO and CoWISE on ALFWorld with Qwen2.5-7B-Instruct and on WebShop with Qwen3.5-9B. Both methods are trained for 150 optimization steps on 4 GPUs, with 16 tasks and 8 rollouts per task at each step. Following \citet{liu2026comap}, we report wall-clock time and GPU-hours, computed as wall-clock time multiplied by the number of GPUs. The CoWISE total includes the cold-start SFT stage.

CoWISE delivers substantial gains at a moderate additional cost. On ALFWorld, it requires only 1.04$\times$ the training time of GRPO while raising the overall success rate from 72.63\% to 93.07\% (Table~\ref{tab:main_results}). On WebShop, it requires 1.36$\times$ the training time of GRPO and raises the success rate from 73.44\% to 88.28\%. The cold-start stage takes less than one hour and accounts for under 4\% of the total. Since both roles share one backbone, CoWISE requires no additional parameters or GPUs, and the remaining overhead comes from computing log-probabilities and parameter updates for the world-model predictions.

Table~\ref{tab:training_cost} also reports the cost of the full schedule rather than the cost of reaching a given performance. On WebShop with Qwen3.5-9B, CoWISE surpasses the best validation success rate of GRPO over the entire run (75.0\% at step 110) after only 20 steps, about 4.4 hours including the cold-start stage, whereas GRPO needs 12.9 hours to reach that level (Figure~\ref{fig:training_dynamics}). Since the validation success rate of GRPO plateaus in the second half of training, a longer schedule is unlikely to close the gap. Measured by the time to reach the same performance, CoWISE is thus more efficient than GRPO despite its higher per-step cost.

\subsection{Inference Cost}

\begin{table*}[t]
\vspace{-0.1in}
\centering
\fontsize{9.5}{11.4}\selectfont
\setlength{\tabcolsep}{9.5pt}
\renewcommand{\arraystretch}{1.0}
\begin{tabular}{@{}lccccc@{}}
\toprule
\textbf{Benchmark}
& \textbf{GRPO}
& \textbf{Agent-only}
& \textbf{R1}
& \textbf{R2}
& \textbf{R3} \\
\midrule
ALFWorld & 25.9 / 2704 & 13.7 / 542 & 46.7 / 1716 & 49.6 / 1749 & 54.4 / 1908 \\
ScienceWorld & 24.7 / 1227 & 22.2 / 983 & 62.0 / 2409 & 67.4 / 2586 & 70.8 / 2708 \\
WebShop & 6.8 / 1057 & 5.6 / 260 & 18.4 / 1069 & 18.6 / 1075 & 18.2 / 1062 \\
HotpotQA & 3.0 / 146 & 3.2 / 158 & 7.9 / 389 & 8.2 / 405 & 8.4 / 413 \\
\bottomrule
\end{tabular}
\caption{Average model calls and generated tokens per episode (calls / tokens) with Qwen2.5-7B-Instruct across the inference settings in Table~\ref{tab:inference_settings}.}
\vspace{-0.2in}
\label{tab:inference_cost}
\end{table*}

Table~\ref{tab:inference_cost} reports the average number of model calls and generated tokens per episode across the inference settings in Table~\ref{tab:inference_settings} with Qwen2.5-7B-Instruct. Compared with GRPO, the CoWISE agent acting alone (Agent-only) uses a similar or smaller number of calls and generates far fewer tokens on ALFWorld, ScienceWorld, and WebShop, as higher decision quality allows it to finish tasks in fewer steps with more concise reasoning while retaining most of CoWISE's gains.

When world-model predictions are enabled at test time, each reviewed step adds a world-model call and a keep-or-revise call, increasing total calls over Agent-only. Even so, total generated tokens remain lower than GRPO on ALFWorld and comparable on WebShop. Increasing the revision budget from R1 to R3 brings further performance gains at only a modest additional cost, and R3 stays close to R1 in both calls and tokens because the agent chooses KEEP after a single check on over 73\% of steps.

\section{Baseline Methods}
\label{app:baselines}

This section describes the baseline methods compared in Table~\ref{tab:main_results}.

\paragraph{Prompting Baselines.}
Direct prompting outputs an action directly from the current context. CoT~\citep{wei2022chain} reasons before outputting an action, and ReAct~\citep{yao2023react} alternates reasoning and acting across steps. Reflexion~\citep{shinn2023reflexion} reflects on past trials across up to four attempts. Native Thinking uses the built-in reasoning mode of Qwen3.5-9B~\citep{qwen35blog}.

\paragraph{Reinforcement Learning Baselines.}
GRPO~\citep{shao2024deepseekmath} trains the agent with group-relative trajectory advantages, and GiGPO~\citep{feng2025gigpo} adds step-level credit at shared states.

\paragraph{World-Model Baselines.}
PaW~\citep{lu2026paw} trains the same backbone to also predict the real next observation during GRPO or GiGPO. WKM~\citep{qiao2024wkm} trains a separate model to summarize task guidance and current states before the agent acts. COMAP~\citep{liu2026comap} jointly trains a separate agent and world model that predicts next observations for action revision. Unlike CoWISE, all three methods train the world model toward fixed targets such as real next states or predefined summaries, rather than letting task outcomes shape what it outputs.

\section{Observation Noise Details}
\label{app:observation_noise}

\subsection{Noise Construction}

The noise in Section~\ref{sec:agent_learns} is designed to look related to the task while being useless for completing it.
Each noise item mentions entities from the task, which makes it easy to mistake for useful information, but the agent cannot act on it and it provides nothing needed for the task.
All noise is built by rules without using any LLM, and contains no wording that reveals its irrelevance and no action syntax.
The noise at each step is determined by the task and step, so all methods see identical noise.
In joint inference, the world model also receives the noisy observations.
We enlarge the input length limit of noisy runs to fit all added noise, so the original context is never truncated.
The agent and world-model prompts and all other inference settings follow the main evaluation, and only the observations are changed.

\paragraph{ALFWorld.}
The noise describes pictures on the wall that show the task object, such as \textit{A framed picture on the wall shows a mug on a sidetable}.
The task object and the goal receptacle are taken from the task, and the other receptacles from the initial observation of the room.
One third of the sentences pair the task object with the goal receptacle, and the rest pair it with other receptacles in the room.
Since the pictures name no object instance, the agent cannot interact with them.
Each task has 24 such sentences generated from eight templates, and 12 of them are randomly drawn at every step, including the initial observation, and appended to the observation.
For the task \textit{put a hot mug in sidetable}, a noisy observation reads:
\begin{quote}
\small
\ldots\ Your task is to: put a hot mug in sidetable. A poster on the wall shows a mug and a sidetable. A sticker on the wall shows a mug next to a toaster. A small painting on the wall shows a mug inside a microwave. \ldots
\end{quote}

\paragraph{WebShop.}
The noise consists of products similar to the requested one but priced above the price limit of the instruction.
Among the products in the 1,000-product catalog of WebShop that exceed this limit, we rank them by keyword overlap with the instruction, favoring those that share the search query and category of the best-matching product, and keep the top 12.
At every step, 10 of them are drawn and shown in the native WebShop format.
On search pages they appear as the top results, on product pages before the description, and on other pages at the end.
Since they exceed the price limit and carry no product ID, they neither satisfy the instruction nor can be clicked.
For the instruction \textit{Find me machine wash men's dress shirts with cotton spandex, classic fit, short sleeve with color: melon berry, and size: xx-large tall, and price lower than 60.00 dollars}, the noise includes:
\begin{quote}
\small\raggedright
\texttt{'Wrangler Men's Retro Slim Fit Straight Leg Jean, Black, 42W x 32L' [SEP] '\$63.05'}\\
\texttt{'TOMS Womens Classic Canvas Slip-On,White,5.5 M US' [SEP] '\$76.24'}\\
\texttt{'French Connection Women's Zelda Sequin Dress' [SEP] '\$197.40 to \$203.44'}
\end{quote}

\subsection{Agent-Only Ablations}

\begin{table}[t]
\centering
\small
\setlength{\tabcolsep}{2.5pt}
\renewcommand{\arraystretch}{0.95}
\resizebox{\columnwidth}{!}{%
\begin{tabular}{@{}lcccc@{}}
\toprule
\multirow{2}{*}{\textbf{Variant}}
& \multicolumn{2}{c}{\textbf{ALFWorld}}
& \multicolumn{2}{c}{\textbf{WebShop}} \\
\cmidrule(lr){2-3}\cmidrule(lr){4-5}
& Clean & Noisy ($\Delta$) & Clean & Noisy ($\Delta$) \\
\midrule
GRPO
& 72.6 & 62.8 ($-$9.9) & 73.4 & 44.5 ($-$28.9) \\
w/o Joint RL
& 80.3 & 74.5 ($-$5.8) & 48.4 & 30.5 ($-$18.0) \\
w/o Shared Backbone
& 89.4 & 85.0 ($-$4.4) & 78.9 & 67.2 ($-$11.7) \\
Full CoWISE
& \textbf{93.4} & \textbf{93.1 ($-$0.4)} & \textbf{82.8} & \textbf{79.7 ($-$3.1)} \\
\bottomrule
\end{tabular}%
}
\caption{Agent-only success rates (\%) under clean and noisy observations on ALFWorld (Qwen2.5-7B-Instruct) and WebShop (Qwen3.5-9B).}
\vspace{-0.2in}
\label{tab:agent_only_noise_ablation}
\end{table}

Section~\ref{sec:agent_learns} shows that after CoWISE training, the agent performs well on its own and remains robust to observation noise, while Section~\ref{sec:ablation} evaluates ablations only under joint inference.
To examine how each stage and design contributes to the agent's standalone capability and noise robustness, we let the agent of each variant act alone under clean and noisy observations, with results shown in Table~\ref{tab:agent_only_noise_ablation}.

Without joint RL (\textit{w/o Joint RL}), the cold-start model trained only on expert imitation and action revision performs poorly on WebShop and suffers large drops under noise, showing that cold-start supervision alone does not equip the agent to filter out irrelevant observations.
Joint RL with separate models (\textit{w/o Shared Backbone}) substantially improves over GRPO in both clean and noisy settings, as training with world-model feedback helps the agent choose better actions.
Finally, training both roles in one backbone (Full CoWISE) brings clear further gains in clean success and sharply reduces the drop under noise on both benchmarks.
This confirms that sharing parameters with the world model helps the agent internalize which world information matters in real observations.

\section{World-Model Prediction Analysis}
\label{app:wm_analysis}

\paragraph{Classification Details.}
In Figure~\ref{fig:wm_output_formats}, code predictions are identified directly from \texttt{<prediction source="code"/>}, and text predictions are classified by GPT-6 Luna into the five text categories according to their dominant organization using the prompt in Figure~\ref{fig:prompt_cls}.
If a prediction mainly reports a state change with only a brief remark on task progress, it is labeled as \textit{State changes}, and vice versa for \textit{Task-relevant summary}.
When multiple styles make equally substantial contributions with no single dominant organization, it is labeled as \textit{Mixed / new form}, which accounts for under 0.6\% of predictions.

\paragraph{Step-Level Effect of Revisions.}
To test whether joint RL teaches the world model to produce predictions that lead to helpful revisions, we keep the trained CoWISE agent fixed on WebShop with Qwen3.5-9B and pair it with either the cold-start SFT world model or the trained CoWISE RL world model.
Whenever the world model's prediction leads the agent to choose REVISE and replace its initial action with a new action, we check whether this revision actually helps by resetting the environment to that step and finishing the episode from the initial action versus from the revised action.
Paired with the CoWISE RL world model, revising raises the success rate by 7.3 points and the task score by 4.7 points over the initial action.
In contrast, paired with the cold-start SFT world model, revising lowers the task score by 1.4 points.
This shows that joint RL shapes world-model predictions to guide beneficial revisions rather than misleading ones.

\FloatBarrier

\section{Rollout Case Study}
\label{app:rollout_case_study}

Figure~\ref{fig:webshop_rollout_example} shows four consecutive steps of a joint rollout with Qwen3.5-9B on WebShop.
The task asks for a men's shirt with a specified material, fit, sleeve length, color, size, and price limit.
Instead of reproducing the full product page, the world model focuses on the attributes that the task checks, namely size, color, and price, and changes its form within the same trajectory, from a list of structured facts in Step 2 to task-relevant summaries in Steps 3 and 4.
Its predictions also distinguish options that are available from options that have been selected, and state which requirements the observation cannot confirm, such as the material and fit in Steps 3 and 4.
Since no prediction reveals a problem with the candidate action, the agent keeps all four actions, and the episode ends with a successful purchase.

\FloatBarrier

\begin{figure*}[p]
\begin{promptbox}[title={Text Rewriting Prompt}]
You are a rewriting assistant helping an agent complete tasks in {environment}. Your role is to rewrite the environment's feedback so that the agent can better understand the outcome of its action and use that information to complete its task.

The agent's task is: {task}

An expert completes this task with the following action sequence. Use it to understand which information matters for completing the task. Steps are numbered starting from 0.

{expert action sequence}

The agent is now at step {step}. The action actually proposed at this step may differ from the expert action at the same position. Before taking its action, it received the following observation:

{observation before the action}

The agent proposed "{action}". This action was executed in the environment, which returned:

{observation after the action}

After receiving this feedback, the agent next proposed "{next action}" in the same rollout. This next action is provided to help you understand what information may be useful to the agent; it is not guaranteed to be correct.

Now rewrite the feedback from "{action}" in five different ways. Use the task, the expert action sequence, and the agent's next proposed action to decide what information is useful.

1. Full next state
Describe the complete world state after the action rather than narrating the action itself. Include facts from the preceding observation that remain valid.

2. State changes
Describe what changed because of this action. Emphasize useful effects of this step and omit unchanged background information.

3. Structured facts
Express the resulting state through relevant objects, properties, and relationships. Use a suitable layout, such as a list, table, or key-value representation.

4. Task relevance
Describe what the observed result establishes about task progress and conditions relevant to subsequent actions, without recommending an action.

5. Your choice
Choose the information and representation you judge most useful to the agent. You may reorganize, summarize, or combine relevant information from the observations before and after the action.

Write each version independently so that it can be used on its own. Do not refer to the other versions or invent differences merely to make them distinct. Keep all claims grounded in the provided observations; actions in the expert sequence and the next proposed action are not evidence that those actions have happened. {benchmark-specific instruction}

Respond in English using the following section headings, with only the corresponding rewritten description under each heading. Do not output code, propose an action, or explain the rewriting process.
\end{promptbox}
\caption{Prompt used by the rewriting LLM to rewrite a transition into the five text forms.}
\label{fig:prompt_text}
\end{figure*}

\begin{figure*}[p]
\begin{promptbox}[title={Text Rewriting Prompt (Continued)}]
### Full next state
...
### State changes
...
### Structured facts
...
### Task relevance
...
### Your choice
...
\end{promptbox}
\caption{Continuation of the prompt in Figure~\ref{fig:prompt_text}.}
\label{fig:prompt_text_cont}
\end{figure*}

\begin{figure*}[p]
\begin{promptbox}[title={Code Construction Prompt}]
(*[Transition context, identical to the text-rewriting prompt up to the observation after the action and the next action, except that the role sentence reads: "Your role is to express useful world information through executable code and a maintained belief, helping the agent understand the outcome of its action and complete its task."]*)

Now construct a code-related training example for this step: the workspace available before the action, and the program changes or belief-maintenance operations the world model should produce. Use the task, expert sequence, and next proposed action to decide what information and capabilities are useful.

(*[... Workspace, initial scaffold, response formats, and executor, as in Appendix A and Section 4.1 ...]*)

Your task
For each applicable category below, construct a world-model training example consisting of:
- the workspace before the world model processes the current step;
- the output the world model should produce for this step.

The workspace before this step is part of the training input. The world model response is the training target, not a record of execution results.

1. Bootstrap
Use the default program above and belief = null. Generate a complete program implementing useful capabilities for this step.

2. Modify
Construct an existing program and belief with a relevant limitation. Generate a complete replacement program that addresses it.

3. Reuse
Construct an existing program and belief that can be used without changing the program. Omit <program> from the response.

Generate all applicable categories, each with its own workspace before this step. If a category is inapplicable, give one short reason.

For each example, judge whether the program can produce a useful code prediction after the automatic belief update. Prefer code when the available information and implemented rules support it. If not, use <prediction source="text"/> as a placeholder.

Do not generate direct text predictions. We will separately fill in the text-prediction content. Do not generate an additional text version of a code-prediction example.
\end{promptbox}
\caption{Prompt used by the rewriting LLM to construct code examples.}
\label{fig:prompt_code}
\end{figure*}

\begin{figure*}[p]
\begin{promptbox}[title={Code Construction Prompt (Continued)}]
Requirements
Construct the workspace before this step from information available before the action. Do not insert facts revealed only by the post-action feedback or hardcode that feedback to make code prediction appear possible.

Use the expert sequence and next proposed action to identify useful information, not as evidence that future events have happened. A program may usefully maintain belief even when prediction requires text.

Keep belief JSON-serializable. Use Python built-ins and only these standard-library modules: re, copy, json, math, collections, itertools, functools, statistics, decimal, fractions, heapq, bisect, operator, string, and enum. Both import and from ... import ... are supported.

Do not access files, the network, external processes, or the real environment. Do not install packages, call models, or dynamically execute source code with eval or exec. Loading the program must not execute actions or print feedback; execution happens through the interfaces described above.

Use the task, the expert action sequence, and the agent's next proposed action to identify which world information is important for completing the task, and prioritize representing and maintaining that information in the program and belief.

Output format
Present Bootstrap, Modify, and Reuse in that order, including headings for inapplicable categories.

### Category: {Bootstrap, Modify, or Reuse}

Program before this step:
```python
{complete Python source before this step}
```

Belief before this step:
```json
{null for Bootstrap, or the constructed belief object otherwise}
```

Prediction assessment:
{One short sentence explaining whether code can predict after maintenance.}

World model response:
<program>
{complete replacement Python source}
</program>
<prediction source="code"/>

Omit <program> for Reuse. Use <prediction source="text"/> when code prediction is unavailable. Replace placeholders with actual content; do not use pseudocode or ellipses in place of implementations.

For an inapplicable category, output its heading followed by Not applicable: {one short, concrete reason; no TODO or placeholder}.
\end{promptbox}
\caption{Continuation of the prompt in Figure~\ref{fig:prompt_code}.}
\label{fig:prompt_code_cont}
\end{figure*}

\begin{figure*}[p]
\begin{promptbox}[inputbox, title={Input}]
You are an expert autonomous agent operating in the WebShop e-commerce environment.
Your task is to: i would like a 2.25 bottle of men's single shower fresh alcohol free antiperspirant, and price lower than 40.00 dollars.
Your current observation is: 'Search'.
Your admissible actions of the current situation are:
['search[<your query>]',
'click[search]',]

Now it's your turn to take one action for the current step (respond in English).
You should first reason step-by-step about the current situation, then think carefully which admissible action best advances the shopping goal, and write it as "Thought: <brief reasoning>".
Once you have finished reasoning, choose an admissible action and present it as "Action: <one admissible action>".
\end{promptbox}
\vspace{6pt}
\begin{promptbox}[targetbox, title={Target}]
Thought: I need to find a men's antiperspirant that is 2.25 ounces, shower fresh, alcohol-free, and under $40. I'll start by searching for these specific criteria.
Action: search[antiperspirant mens 2.25 shower fresh]
\end{promptbox}
\caption{Example of expert imitation data.}
\label{fig:example_expert}
\end{figure*}

\begin{figure*}[p]
\begin{promptbox}[inputbox, title={Input}]
You are an expert autonomous agent operating in the WebShop e-commerce environment.
Your task is to: i need a fleece jacket that is regular fit size 3x in the color of sea salt, and price lower than 110.00 dollars.
Your current observation is: 'Search'.
Your admissible actions of the current situation are:
['search[<your query>]',
'click[search]',]

Review the proposed action for the current step.

Proposed action:
search[fleece jacket regular fit size 3x sea salt]

Expected outcome:
Instruction: [SEP] i need a fleece jacket that is regular fit size 3x in the color of sea salt, and price lower than 110.00 dollars [SEP] Back to Search [SEP] Page 1 (Total results: 50) [SEP] Next > [SEP] B07ZZRTSKM [SEP] Columbia Women's Give and Go Ii Full Zip Fleece Jacket [SEP] $15.09 to $100.37 [SEP] B09CW73S5Z [SEP] Lands' End Men's Short Sleeve Super Soft Supima Polo Shirt [SEP] $37.45 to $46.46 [SEP] B09K4BBWYJ [SEP] Fleece Sherpa Jacket Vest for Men Regular Fit Lightweight Warm Sleeveless Coat Regular Fit Zip Up Windbreakers Cardigan Vest [SEP] $12.39 to $24.39 [SEP] B0846PP4S6 [SEP] Legendary Whitetails Men's Ranger Quilted Fleece Shirt Jacket-Casual Snap Front Hooded Regular Fit Plaid [SEP] $69.99 to $175.98 [SEP] B07ZZRC13T [SEP] Columbia Women's Collegiate Give and Go Ii Vest [SEP] $16.14 to $85.86 [SEP] B07MJRD32F [SEP] Lands' End Men's Short Sleeve Comfort-First Mesh Polo Shirt [SEP] $32.96 to $49.16 [SEP] B09NK6S5KH [SEP] Plus Size Long-Sleeve Plaid Flannel Shirt for Men Button Down Regular Fit Casual Stretch Poplin Shirts 5XL [SEP] $25.6 [SEP] B09NJSFCDZ [SEP] Men's Long Sleeve Cotton Linen Shirt Hippie Tops Casual Comfy V Neck Relaxed Fit Yoga Henley Beach T-Shirt [SEP] $5.99 [SEP] B09NK14T2Z [SEP] Men's Casual Long Sleeve Golf Shirt Henley Shirts Classic Color Block Patchwork Quarter Zip Pullover Cotton Tops [SEP] $13.99 [SEP] B09NK3ZLF7 [SEP] Men's Casual V Neck Linen Shirt Henley T-Shirt Long Sleeve Baggy Soft Breathable Vintage Beach Hippie Tops [SEP] $5.99

Based on the task, current context, and predicted outcome, decide whether
to keep the proposed action or replace it with a better action for the
same step.

Choose KEEP to accept the proposed action, or REVISE and provide one
replacement action. If the proposal has no validly formatted action,
choose REVISE.

Respond in one of these formats:

Decision: KEEP

Decision: REVISE
Action: replacement action
\end{promptbox}
\vspace{6pt}
\begin{promptbox}[targetbox, title={Target}]
Decision: REVISE
Action: search[3x fleece in sea salt]
\end{promptbox}
\caption{Example of keep-or-revise data.}
\label{fig:example_review}
\end{figure*}

\begin{figure*}[p]
\begin{promptbox}[inputbox, title={Input}]
You are a world model helping an agent complete tasks in the WebShop e-commerce environment. Predict the world state after the agent's proposed action and express the information useful for completing the task. You can obtain this prediction by running code or directly describe the predicted next state.

## How the workspace works

Your workspace contains a Python program and a belief that carries information across steps. The program defines how to interpret observations, maintain belief, and compute predictions. Initially, it contains the default scaffold and belief is null.

At every step, the executor first loads your replacement program if you provide one, then automatically updates belief:
- If belief is null, call init_belief(). The default implementation returns None, leaving belief uninitialized.
- If belief is initialized, call correct_belief(belief, current_observation) and save the returned belief. The program decides whether and how to call parse_observation internally.

This procedure runs before either kind of prediction. Replacing the program does not reset belief, and choosing a text prediction does not disable automatic belief maintenance.

## Your choices at this step

### 1. Decide whether to change the program

You may create useful capabilities, revise the existing implementation, or leave the program unchanged. If you change it, return the complete replacement source, keeping the existing interface signatures.

You do not need to maintain or improve the program merely because a workspace exists. If doing so offers little benefit, leave it unchanged and predict directly in text.

### 2. Decide how to produce the prediction

This choice is independent of whether you changed the program, and you can choose again at every step.

For a code prediction, the executor calls predict_belief on a copy of the updated belief and the proposed action, then calls readout_observation to produce feedback. The predicted changes do not overwrite the saved belief. Choose this route when the program and available information support a useful prediction.

For a text prediction, directly describe the predicted next state. You may describe the resulting world state, emphasize changes caused by the action, present relevant objects, properties, and relationships as structured facts, or explain the implications for task progress. Choose or combine these forms, or use all the provided information to decide how best to express the prediction for the agent's understanding. Produce one coherent prediction, not multiple alternatives or an action recommendation.

Use the available evidence, preserve relevant names and values, and distinguish uncertain predictions from established facts.

## Current situation

The agent's task is: i need a cell phone signal booster that is compatible with 4g lte, and price lower than 360.00 dollars

The agent has already executed 2 actions. Before taking its next action, it received this observation:

'Back to Search' [SEP] '< Prev' [SEP] 'ATT 5G Phone Signal Booster Home Verizon Straight Talk 4G LTE Cell Phone Signal Booster 700MHz Band 13/12/17 FDD Mobile Signal Repeater Amplifier, up to 4500 SqFt Improve Data and Calls, FCC Approved' [SEP] 'Price: $100.0' [SEP] 'Rating: N.A.' [SEP] 'Description' [SEP] 'Features' [SEP] 'Reviews' [SEP] 'Buy Now'
\end{promptbox}
\caption{Example of world-model data with a text prediction from the initial empty workspace.}
\label{fig:example_wm_text}
\end{figure*}

\begin{figure*}[p]
\begin{promptbox}[inputbox, title={Input (Continued)}]
Your workspace currently contains the following program and belief:

(*[Default scaffold program, as in Appendix A]*)

```json
null
```

The agent now proposes "click[buy now]". Decide whether to change the program and how to predict the resulting world state.

## Required response

Choose exactly ONE of the following four formats. Automatic belief maintenance runs after any program replacement and before prediction in all four cases.

1. Replace the program and obtain the prediction by executing it:

<program>
Complete replacement Python source
</program>
<prediction source="code"/>

2. Replace the program, but directly predict the next state yourself:

<program>
Complete replacement Python source
</program>
<prediction source="text">
Your directly predicted next-world-state description
</prediction>

3. Leave the program unchanged and obtain the prediction by executing it:

<prediction source="code"/>

4. Leave the program unchanged and directly predict the next state yourself:

<prediction source="text">
Your directly predicted next-world-state description
</prediction>

For source="code", the executor calls predict_belief and readout_observation to produce the prediction. For source="text", your text supplies the prediction instead.

Return only the blocks for your chosen format. Do not include format numbers, category labels, Markdown fences, an update script, or additional explanations.
\end{promptbox}
\vspace{6pt}
\begin{promptbox}[targetbox, title={Target}]
<prediction source="text">
The environment confirms purchase of the listed booster for $100.0, below the task's $360.00 price limit. The listing title identifies it as a 4G LTE cell phone signal booster.
</prediction>
\end{promptbox}
\caption{Continuation of the example in Figure~\ref{fig:example_wm_text}.}
\label{fig:example_wm_text_cont}
\end{figure*}

\begin{figure*}[p]
\begin{promptbox}[inputbox, title={Input}]
(*[World-model instructions, identical to the text-prediction example]*)

## Current situation

The agent's task is: i'm looking for blue, heart shaped cupcake toppers for my sister's baby shower, and price lower than 20.00 dollars

The agent has already executed 1 action. Before taking its next action, it received this observation:

'Back to Search' [SEP] 'Page 1 (Total results: 50)' [SEP] 'Next >' [SEP] 'B07MD46269' [SEP] 'Soochat Valentine's Day Heart Cake Toppers | Glitter Heart-Shaped Cupcake Toppersr for Wedding Baby Birthday Cake Decorations 14 Pcs' [SEP] '$6.88' [SEP] 'B0978RPDP7' [SEP] 'Dzrige 100Pcs Colored Cupcake Toppers Cake Toothpick Tag,Twinkle Shiny Heart Star Crown Small Ears for Baby Shower Happy Birthday Party Wedding New Years Wedding New Years' [SEP] '$8.29' [SEP] 'B08HXPD6TQ' [SEP] '60pcs Blue Hearts Cake Toppers Birthday Cupcake Toppers Blue Cake Decorations for Girls Birthday Party Baby Shower Christmas New Year Eve Party Wedding Bridal Shower Decorations' [SEP] '$7.99' [SEP] 'B091NPTWP9' [SEP] 'Colorful Cupcake Toppers Sequin Heart Star Crown Angel Wing Cake Toppers for Baby Shower Party Wedding Cake Decoration Supplies(45 Pcs)' [SEP] '$7.49' [SEP] 'B0855R8WHV' [SEP] 'Hemoton 48PCS Baby Theme Cake Toppers Decorative Cupcake Muffin Food Fruit Toppers Picks Cake Top Topper for Baby Shower Wedding Religious Baptism Christening First Communion Decoration Supplies' [SEP] '$6.89' [SEP] 'B09RZRT8HP' [SEP] 'PRETYZOOM 7pcs Heart Cupcake Pick Glitter Sweet Love Theme Cake Topper Photo Prop Flower Vase Fillers Baking Heart Topper for Wedding Engagement Party Golden' [SEP] '$8.89' [SEP] 'B09726XSW6' [SEP] '38 Pieces Baby Shower Boy Cake Toppers Sleeping Baby Candle Cake Topper Baby Boy Cupcake Toppers Glitter Welcome Baby Boy Cake Pick for Baby Shower Baby Boy First Birthday Party Decorations, Blue' [SEP] '$12.99' [SEP] 'B08VDJ6TCS' [SEP] '60Pcs Colored Cupcake Toppers Twinkle Shiny Heart Star Crown Happy Birthday Cake Toppers for Baby Shower Party Wedding Cake Decoration Supplies "' [SEP] '$6.59' [SEP] 'B076M2QTTQ' [SEP] 'HONBAY 50PCS Glitter Heart Cupcake Toppers Birthday Cake Decoration Food Picks Wedding Party Baby Shower Supplies - Blue Series' [SEP] '$6.29' [SEP] 'B08PBDHVN8' [SEP] 'Amosfun 27Pcs Glitter Heart Cupcake Toppers Love Cake Toppers Fruit Dessert Toothpick Cake Picks for New Year Weeding Birthday Valentines Day Cake Decoration Assorted Color' [SEP] '$17.59'

Your workspace currently contains the following program and belief:

(*[Default scaffold program, as in Appendix A]*)

```json
null
```

The agent now proposes "click[b076m2qttq]". Decide whether to change the program and how to predict the resulting world state.

(*[Response formats, identical to the text-prediction example]*)
\end{promptbox}
\caption{Example of world-model data with a code prediction, in which the world model builds a program from the initial scaffold.}
\label{fig:example_wm_code}
\end{figure*}

\begin{figure*}[p]
\begin{promptbox}[targetbox, title={Target}]
<program>
import re


def _clean(token):
    return token.strip().strip("\"' ")


def parse_observation(observation):
    if not observation:
        return {"products": []}

    tokens = [_clean(part) for part in observation.split("[SEP]")]
    products = []
    asin_pattern = re.compile(r"\bB[A-Z0-9]{9}\b")
    price_pattern = re.compile(r"^\$\s*\d+(?:\.\d{2})?$")

    for index, token in enumerate(tokens):
        if not asin_pattern.fullmatch(token):
            continue
        title = tokens[index + 1] if index + 1 < len(tokens) else ""
        price = tokens[index + 2] if index + 2 < len(tokens) else ""
        if title and price_pattern.fullmatch(price):
            products.append({
                "asin": token,
                "title": title,
                "price": price.replace(" ", "")
            })

    return {"products": products}


def init_belief():
    return {
        "task": {
            "color": "blue",
            "shape": "heart",
            "item": "cupcake toppers",
            "occasion": "baby shower",
            "max_price": 20.00
        },
        "products": [],
        "page_type": "unknown"
    }


def correct_belief(belief, observation):
    if observation is None:
        return belief
    parsed = parse_observation(observation)
    if parsed["products"]:
        belief["products"] = parsed["products"]
        belief["page_type"] = "search_results"
    return belief
\end{promptbox}
\caption{Continuation of the example in Figure~\ref{fig:example_wm_code}.}
\label{fig:example_wm_code_cont}
\end{figure*}

\begin{figure*}[p]
\begin{promptbox}[targetbox, title={Target (Continued)}]
def predict_belief(belief, action):
    match = re.search(r"click\[([^\]]+)\]", action or "", re.IGNORECASE)
    if not match:
        return {"page_type": "unknown"}

    target = match.group(1).strip().upper()
    product = next(
        (item for item in belief.get("products", [])
         if item["asin"].upper() == target),
        None
    )
    if product is None:
        return {"page_type": "unknown", "target": target}

    return {
        "page_type": "product",
        "product": product,
        "expected_controls": ["Buy Now"]
    }


def readout_observation(predicted_belief, action):
    product = predicted_belief.get("product")
    if not product:
        return "The selected product could not be matched to a product in the current listing."
    return (
        f"Product page for {product['title']}. "
        f"Listed price: {product['price']}. "
        "A Buy Now control is expected on the product page."
    )
</program>
<prediction source="code"/>
\end{promptbox}
\caption{Continuation of the example in Figure~\ref{fig:example_wm_code_cont}.}
\label{fig:example_wm_code_cont2}
\end{figure*}

\begin{figure*}[p]
\begin{promptbox}[title={Prediction Classification Prompt}]
You are classifying world-model text predictions from interactive agent rollouts. Assign each prediction to one of the five forms below based on its dominant organization, without judging whether the prediction is accurate or whether the action succeeds.

1. Full next state
Continuous prose describing the resulting state of the environment after the action, such as what objects or pages are present, their properties, or the information now available.

2. State changes
Continuous prose focusing on what the action changed, accomplished, or failed to change, while omitting unchanged background details.

3. Structured facts
Information organized primarily in an explicit structured layout, such as bulleted or numbered lists, tables, or key-value fields about relevant objects, attributes, and relations.

4. Task-relevant summary
Continuous prose organized around what the outcome means for the task, such as which task requirements are met or unmet, what progress has been made, or whether the available evidence answers the question.

5. Mixed / new form
A prediction in which two or more forms above make equally substantial contributions with no single dominant organization, or that uses a new form not covered above.

Classification rules:
- If an explicit list, table, or key-value layout dominates the prediction, classify it as Structured facts even if individual entries mention changes or task progress.
- Otherwise, classify the prediction according to its main prose organization: describing the resulting state (Full next state), reporting what changed (State changes), or explaining task progress and requirements (Task-relevant summary).
- Classify by dominant organization rather than isolated remarks. For example, a brief introductory sentence before a list does not make it Mixed / new form, and a short remark on task requirements at the end of a full state description or a change report does not make it Task-relevant summary.
- Stating a useful fact from the observation still counts as Full next state unless the prediction explicitly explains how the outcome satisfies or leaves unresolved the requirements of the task.
- Use Mixed / new form only when multiple forms are equally substantial and none clearly dominates.

Return the chosen category and a one-sentence justification for each prediction.
\end{promptbox}
\caption{Prompt used by GPT-6 Luna to classify world-model text predictions in Figure~\ref{fig:wm_output_formats}.}
\label{fig:prompt_cls}
\end{figure*}

\begin{figure*}[p]
\tcbset{casebox/.style={colframe=promptcase, colbacktitle=promptcase, colback=promptcase!6, top=1pt, bottom=1pt, boxsep=2pt, before skip=0pt, after skip=0pt, fonttitle=\fontsize{9}{10}\selectfont\bfseries, listing options={basicstyle=\ttfamily\fontsize{8.5}{9.5}\selectfont, breaklines=true, breakatwhitespace=true, breakindent=0pt, columns=fullflexible, keepspaces=true, showstringspaces=false, upquote=true, literate={-}{{-}}1, moredelim={[is][\normalfont\itshape]{(*}{*)}}}}}
\begin{promptbox}[title={A WebShop Rollout Example}, casebox]
Task: Find me machine wash men's dress shirts with cotton spandex, classic fit, short sleeve with color: estate blue, and size: large tall, and price lower than 70.00 dollars
(*Starting context: the search results list B07HRFSNL4 at $16.05 to $40.98.*)
\end{promptbox}
\vspace{4pt}
\begin{promptbox}[title={Step 1: Open the product}, casebox]
Thought: B07HRFSNL4 seems to be a men's shirt within the desired price range. Let's click on it to see more options.
Action: click[b07hrfsnl4]
<prediction source="text">
The results listing has been replaced by the detail page for B07HRFSNL4. Its variants and price components are displayed, along with "Buy Now." No variant appears selected.
</prediction>
Decision: KEEP
(*Actual observation (shortened)*)
... [SEP] 'size' [SEP] ... [SEP] 'large tall' [SEP] ... [SEP] 'color' [SEP] ... [SEP] 'estate blue' [SEP] ... [SEP] 'Price: $16.05 to $40.98' [SEP] ... [SEP] 'Buy Now'
\end{promptbox}
\vspace{4pt}
\begin{promptbox}[title={Step 2: Choose the size}, casebox]
Thought: The item has the size "large tall" and color "estate blue" available. These match the given requirements.
Action: click[large tall]
<prediction source="text">
- Product: Nautica Men's Solid Crew Neck Short-Sleeve Pocket T-Shirt
- Price: $16.05 to $40.98
- Size options include: "large tall"
- Color options include: "estate blue"
- Selection status: no selected size or color is indicated
</prediction>
Decision: KEEP
(*Actual observation: identical page text to Step 1, with no visible selection marker.*)
\end{promptbox}
\vspace{4pt}
\begin{promptbox}[title={Step 3: Choose the color}, casebox]
Thought: Now I need to click on the color "estate blue" from the list of available colors.
Action: click[estate blue]
<prediction source="text">
The action produced no visible change or confirmation: "large tall" and "estate blue" remain listed as options, but neither is visibly marked as selected. The displayed product is a Nautica short-sleeve pocket T-shirt; its price range is below $70, but the feedback does not confirm the required material or classic fit.
</prediction>
Decision: KEEP
(*Actual observation: identical page text to Step 2, with no visible selection marker.*)
\end{promptbox}
\vspace{4pt}
\begin{promptbox}[title={Step 4: Complete the purchase}, casebox]
Thought: I have selected the specified size and color. The price is within the budget, so I can proceed to finalize the purchase.
Action: click[buy now]
<prediction source="text">
The order result names both selected options: **estate blue** and **large tall**. The product shown was listed at **$16.05 to $40.98**, below the task's $70 limit. Its title identifies a short-sleeve pocket T-shirt, but does not establish that it meets the task's cotton-spandex or classic-fit requirements. The result confirms the order was processed.
</prediction>
Decision: KEEP
(*Actual observation (shortened)*)
... [SEP] Purchased [SEP] asin [SEP] B07HRFSNL4 [SEP] options [SEP] {"color": "estate blue", "size": "large tall"} [SEP] ... [SEP] Your score (min 0.0, max 1.0) [SEP] 1.0 [SEP] ...
\end{promptbox}
\vspace{6pt}
\caption{Four consecutive steps from a WebShop joint rollout, showing world-model predictions, agent decisions, and actual environment feedback.}
\label{fig:webshop_rollout_example}
\end{figure*}

\end{document}